\documentclass[letterpaper]{article} % DO NOT CHANGE THIS
\usepackage{aaai2027} % DO NOT CHANGE THIS

\usepackage[hyphens]{url} % DO NOT CHANGE THIS
\usepackage{graphicx} % DO NOT CHANGE THIS
\usepackage{natbib} % DO NOT CHANGE THIS AND DO NOT ADD ANY OPTIONS TO IT
\usepackage{caption} % DO NOT CHANGE THIS AND DO NOT ADD ANY OPTIONS TO IT
\usepackage{amsmath}
\usepackage{amssymb}

\usepackage{booktabs}
\usepackage{multirow}
\usepackage{makecell}

\usepackage{algorithm}
\usepackage{algorithmic}

\title{Trajectory Drift Guides Dynamic Inference for Image Restoration}

\author{
    Qi Yu, Hanlin Wu\thanks{Corresponding author.}, Xiaohui Sun
}

\affiliations{
    School of Information Science and Technology, Beijing Foreign Studies University, Beijing, China\\
    \{202520229004, hlwu, 202420229002\}@bfsu.edu.cn
}

\begin{document}

\maketitle

\begin{abstract}
Image restoration is spatially heterogeneous: regions within the same degraded image can differ substantially in content complexity, degradation severity, and recoverable information. However, iterative generative restorers typically apply a shared sampling or decoding schedule to all spatial locations, without adapting regional updates to their evolving restoration states. Existing adaptive approaches often rely on auxiliary learned predictors or architectures explicitly designed for spatially varying computation. We ask whether spatial adaptation can instead be driven directly by intermediate states already produced during inference. To this end, we introduce Trajectory-Drift-Guided Image Restoration (DriftIR), a continuous masked-autoregressive restoration framework with trajectory-guided dynamic inference. At each outer autoregressive round, a conditional diffusion token head generates continuous latent proposals for the currently masked positions and exposes a sequence of predicted-clean estimates during the same sampling pass. We define the temporal variation of these estimates as \emph{trajectory drift} and use it to guide commit--remask decisions: proposals with lower trajectory drift are committed as visible context, whereas the remaining positions stay masked and receive new proposals in subsequent rounds under updated context. This inference-only policy requires neither policy-specific supervision nor a separately trained confidence or routing model. Extensive experiments show that DriftIR achieves competitive restoration quality against strong existing methods and outperforms static DriftIR inference across all reported quality metrics at comparable inference time.
\end{abstract}

\section{Introduction}

\begin{figure}[t]
    \centering
    \includegraphics[width=\columnwidth]{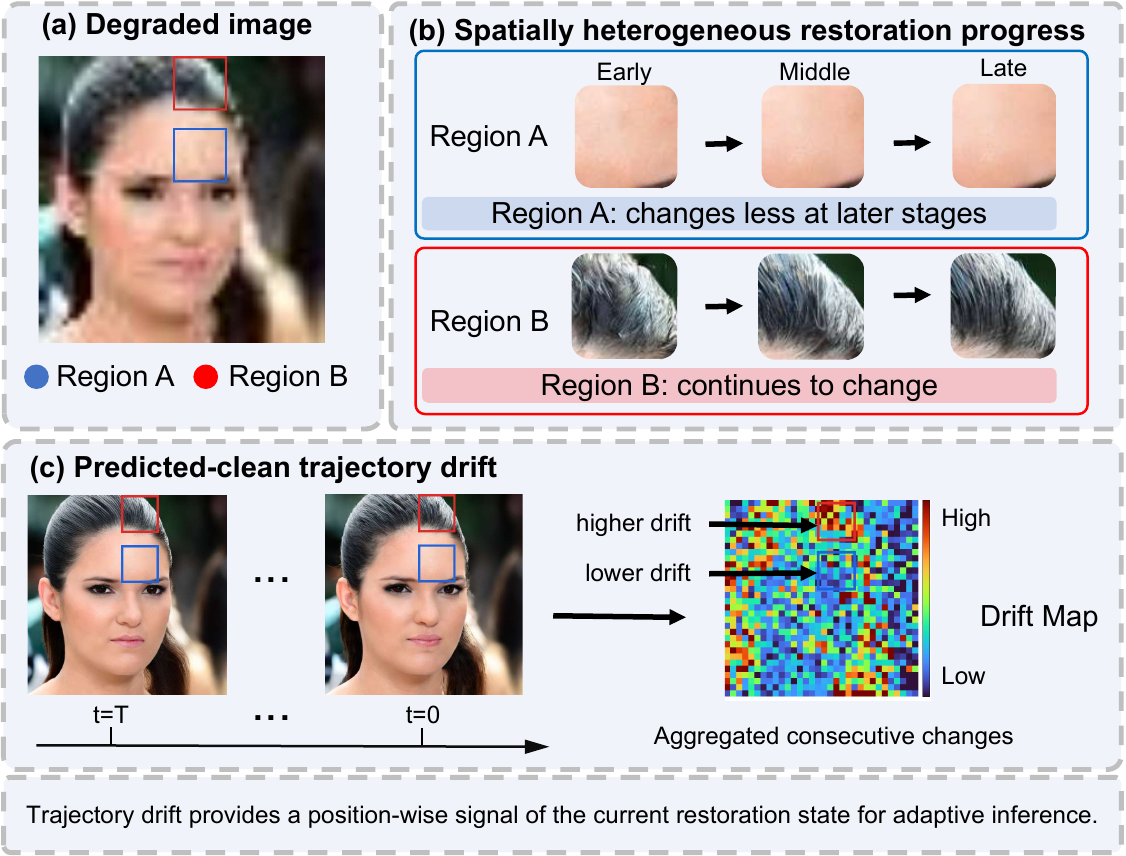}
    \caption{
    Motivation and key insight of DriftIR.
    (a) A degraded image with two representative regions.
    (b) During iterative restoration, different regions may evolve at different
    rates: Region A changes less at later stages, whereas Region B continues
    to change.
    (c) Within a sampling pass, DriftIR aggregates changes between consecutive
    predicted-clean estimates into a spatial trajectory-drift map.
    }
    \label{fig:spatial_progress}
\end{figure}

Image restoration aims to recover high-quality images from degraded observations. Modern convolutional, Transformer, and state-space architectures have achieved substantial progress across diverse restoration tasks~\cite{liang2021swinir,Zamir2022Restormer,Guo2024MambaIR}, while generative methods have further improved the recovery of realistic details under ambiguous degradations~\cite{Yue2023ResShift,lin2024diffbir,yue2024difface,Ohayon2025pmrf}. Restoration difficulty, however, is spatially heterogeneous: regions within the same degraded image may differ substantially in content complexity, degradation severity, and recoverable information. In iterative generative restoration, the remaining restoration needs of different regions may also evolve differently during inference. Yet most iterative generative restorers process all spatial locations under a shared sampling or decoding schedule. Such uniform scheduling does not explicitly adapt regional updates to their evolving restoration states.

Prior work has demonstrated the value of spatially adaptive computation in image restoration. Existing methods route image patches to branches of different capacities, learn spatially sparse execution masks, terminate regional processing at different network depths, or selectively process areas affected by non-uniform degradations~\cite{kong2021classsr,Wang2021SMSR,wang2022ape,Purohit2021SPAIR,Mao2024AdaRevD,Nguyen2025ENAF}. Recent diffusion-based approaches further allocate denoising computation across regions using learned information-gain estimators, timestep-conditioned attention masks, or quadtree-based sparse structures~\cite{fan2024adadiffsr,Moser2025YODA,yang2026qdm}. Taken together, these methods derive adaptive decisions from auxiliary learned predictors, input-dependent spatial structures, or mechanisms explicitly designed for region-dependent execution. This raises a complementary question: \emph{can regional adaptation instead be driven directly by signals already produced during inference, without training an auxiliary policy or confidence model?}

Our key observation is that the intermediate states produced during diffusion sampling already contain useful information about the current restoration status of different spatial positions. During diffusion sampling, the model repeatedly estimates the underlying clean sample. At each position, these estimates form a predicted-clean trajectory. Some trajectories vary only slightly during sampling, whereas others continue to change substantially. We characterize this temporal variation as \emph{trajectory drift}. Empirically, lower trajectory drift tends to correspond to smaller current proposal error, suggesting that it can serve as a useful position-wise signal for inference-time adaptation. Because the required intermediate estimates are already produced during the same sampling pass, computing trajectory drift requires no additional denoiser evaluations.

Trajectory drift provides a position-wise inference signal. This leads to a second question: \emph{what inference architecture can effectively translate this trajectory-derived signal into spatially differentiated updates?} Standard diffusion restoration does not directly provide such a mechanism, as its denoising process typically updates the entire spatial representation under a shared timestep schedule. It is therefore nontrivial to commit selected proposals as context while leaving the remaining positions for subsequent prediction. We address this question with Trajectory-Drift-Guided Image Restoration (DriftIR), which couples diffusion-based proposal generation with masked autoregression in a continuous VAE latent space. The masked-autoregressive backbone progressively incorporates committed latent proposals as visible context, while a conditional diffusion token head generates continuous restoration proposals and their predicted-clean trajectories for the remaining masked positions. At each autoregressive round, proposals with sufficiently low trajectory drift are committed, whereas the remaining positions stay masked and receive new proposals under the updated context. In this way, the inner diffusion process provides both restoration proposals and trajectory signals, while the outer masked-autoregressive process translates these signals into position-wise dynamic inference. The policy operates only during inference and requires neither policy-specific supervision nor a separately trained confidence or routing model.

Extensive experiments show that trajectory-guided DriftIR consistently outperforms static inference at comparable inference time, while achieving competitive restoration quality against strong existing methods. Further experiments on existing diffusion restorers show that trajectory drift can guide their inference without additional training, demonstrating its applicability beyond masked autoregression.

Our main contributions are summarized as follows:
\begin{itemize}
    \item We introduce \emph{trajectory drift}, a position-wise measure of the temporal variation among intermediate predicted-clean estimates produced during diffusion sampling. Its computation reuses states already available during inference and requires neither policy-specific supervision nor additional denoiser evaluations.

    \item We develop \textbf{DriftIR}, which couples a conditional diffusion token head with continuous masked autoregression. DriftIR keeps the inner diffusion sampling process unchanged and uses trajectory drift to control the outer commit--remask process, allowing different spatial positions to undergo different numbers of proposal-generation rounds under progressively updated context.

    \item Extensive experiments show that trajectory-guided DriftIR achieves better restoration quality than static inference at comparable inference time, while remaining competitive with strong existing restoration methods. Applying trajectory drift to existing diffusion restorers further demonstrates its applicability beyond masked autoregression without additional training.
\end{itemize}
\section{Related Work}
\label{sec:related}

\begin{figure*}[t]
    \centering
    \includegraphics[width=0.98\textwidth]{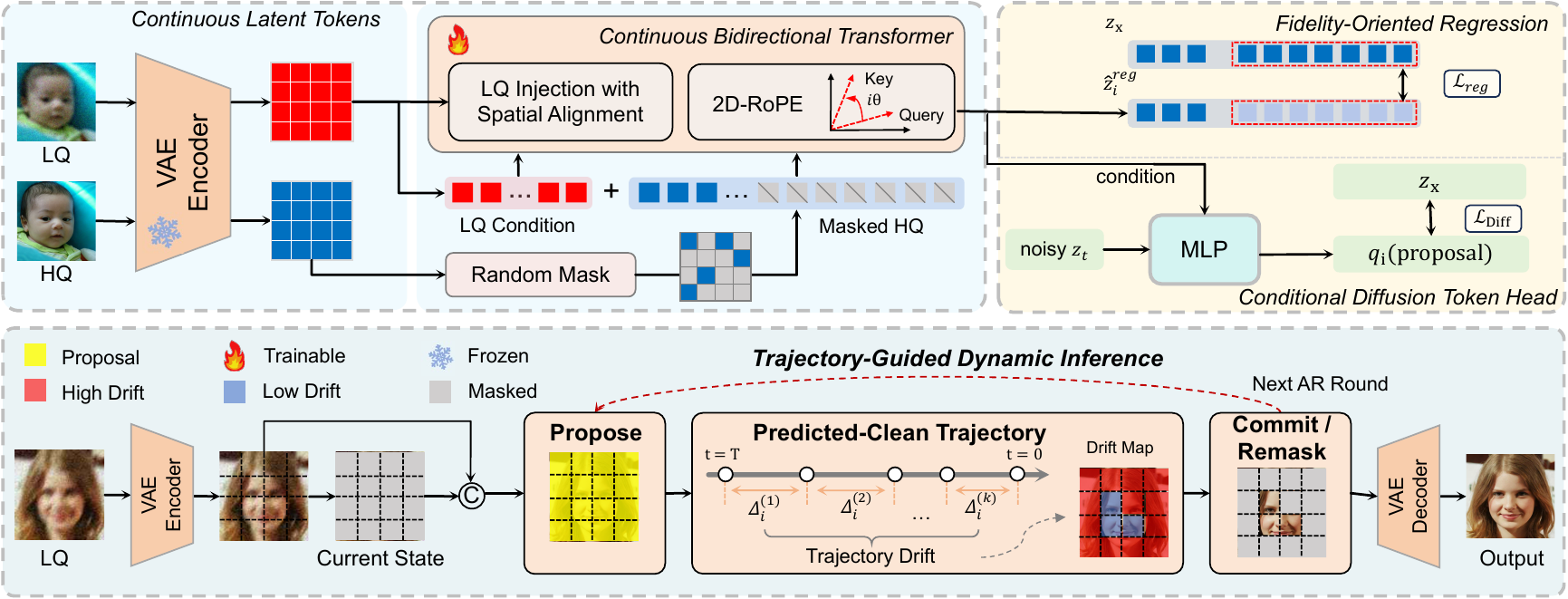}
    \caption{Overview of DriftIR. A conditional masked-autoregressive backbone operating on continuous latents predicts tokens at the currently masked positions. DriftIR measures intra-round trajectory drift from intermediate predicted-clean estimates, commits lower-drift proposals as visible context, and remasks the remaining positions to receive new proposals in later autoregressive rounds. Here, $i$ indexes a spatial latent position. The policy operates only during inference and requires no separately trained confidence or routing model.}
    \label{fig:Framework}
\end{figure*}

\subsection{Generative and Autoregressive Restoration}

Generative restoration methods exploit learned image priors to recover plausible details under severe or ambiguous degradations. Codebook-based approaches employ discrete visual priors for blind face restoration~\cite{gu2022vqfr,zhou2022codeformer,wang2023restoreformer++}, whereas diffusion- and flow-based methods leverage continuous generative priors for image restoration~\cite{wu2024seesr,yue2024difface,lin2024diffbir,wang2024stablesr,Ohayon2025pmrf,wu2024OSEDiff}.

Visual autoregressive modeling provides another formulation for image generation. VAR performs discrete next-scale prediction, whereas MAR extends masked autoregression to continuous latent tokens through diffusion-based token modeling~\cite{Tian2024VAR,li2024MAR}. Recent methods, including VarFormer, VARSR, and RestoreVAR, further adapt autoregressive priors and conditioning mechanisms to image restoration~\cite{Wang2025VarFormer,Qu2025VARSR,Rajagopalan2026RestoreVAR}. DriftIR builds on continuous masked autoregression for conditional restoration and uses its active and committed token states to support trajectory-guided commit--remask inference.

\subsection{Dynamic Inference for Image Restoration}

Dynamic restoration methods allocate computation according to local content, degradation, or estimated processing difficulty. SMSR learns spatial and channel masks to skip redundant computation, while ClassSR routes image patches to branches with different capacities~\cite{Wang2021SMSR,kong2021classsr}. APE, AdaRevD, and ENAF enable patch-wise early exiting at different network depths~\cite{wang2022ape,Mao2024AdaRevD,Nguyen2025ENAF}, whereas SPAIR localizes spatially varying degradations and selectively processes affected regions~\cite{Purohit2021SPAIR}.

Recent diffusion-based methods further adapt iterative computation across spatial locations. AdaDiffSR estimates regional information gain to allocate denoising timesteps, YODA modulates regional denoising through input- and timestep-conditioned attention, and QDM employs input-derived quadtrees for spatially sparse diffusion computation~\cite{fan2024adadiffsr,Moser2025YODA,yang2026qdm}. These approaches adapt network paths, processing depth, or regional denoising computation through learned estimators, input-conditioned spatial structures, or architecture-specific routing mechanisms. DriftIR addresses a complementary problem: rather than introducing a spatially sparse backbone or training an auxiliary regional controller, it derives position-wise trajectory drift from predicted-clean trajectories already produced during sampling and uses it to guide which proposals are committed and which positions remain masked across autoregressive rounds.

\subsection{Adaptive Decoding and Inference-Time Guidance}

Iterative generative models often use token-selection signals to determine which predictions should be retained or resampled. MaskGIT ranks discrete tokens using predicted categorical probabilities, whereas Token-Critic trains an auxiliary Transformer to evaluate sampled tokens and guide resampling~\cite{chang2022maskgit,Lezama2022TokenCritic}. ConfidenceSR similarly introduces a learned confidence estimator to guide iterative token updates in super-resolution~\cite{Peng2024ConfidenceSR}. The categorical probabilities used by discrete masked-token models do not directly transfer to continuous latent prediction, while learned critics require an additional evaluator and dedicated training. DriftIR instead derives trajectory drift from predicted-clean trajectories exposed during continuous token sampling.

A related line of work adapts diffusion restoration by modifying the sampling objective or generation condition at inference time. DiffBIR introduces explicit restoration guidance with a tunable scale to balance fidelity and realism during sampling~\cite{lin2024diffbir}, while InstantIR dynamically updates its generation condition according to the evolution of intermediate generative references~\cite{huang2024instantir}. DriftIR also exploits intermediate generative states, but uses their position-wise intra-round variation to determine which current proposals are committed and which positions remain masked in subsequent autoregressive rounds. Unlike guidance-based methods, it does not modify the sampling objective or generation condition, and computing trajectory drift requires neither a separately trained evaluator nor additional denoiser evaluations.
\section{Method}
\label{sec:method}

\subsection{Conditional Continuous Masked Autoregression}
\label{sec:backbone}

\paragraph{Continuous Masked Latent Modeling.}
As illustrated in Figure~\ref{fig:Framework}, DriftIR performs conditional continuous masked autoregression in a VAE latent space. Given a degraded image $Y$ and its clean target $X$, a frozen KL-VAE encoder $\mathcal{E}$ maps them to latent grids, which are further converted into $N$ continuous spatial tokens of dimension $C$:
\begin{equation}
\mathbf{z}_{x}
=
\operatorname{Patchify}\!\left(\mathcal{E}(X)\right),
\qquad
\mathbf{z}_{y}
=
\operatorname{Patchify}\!\left(\mathcal{E}(Y)\right).
\label{eq:latent_tokens}
\end{equation}
Following continuous masked autoregression~\cite{li2024MAR}, training samples a set of masked target positions $\mathcal{M}\subseteq\{1,\ldots,N\}$, with $\bar{\mathcal{M}}$ denoting its visible complement. The Transformer encoder jointly processes the degraded tokens $\mathbf{z}_{y}$ and visible target tokens $\mathbf{z}_{x,\bar{\mathcal{M}}}$. The decoder inserts learned mask embeddings at the missing target positions and produces contextual representations for their prediction:
\begin{equation}
\mathbf{H}_{\mathcal{M}}
=
\mathcal{F}_{\theta}
\left(
\mathbf{z}_{y},
\mathbf{z}_{x,\bar{\mathcal{M}}};
\mathcal{M}
\right)
\in
\mathbb{R}^{|\mathcal{M}|\times D},
\label{eq:masked_context}
\end{equation}
where $\mathcal{F}_{\theta}$ denotes the complete Transformer encoder--decoder mapping, and $\mathbf{H}_{\mathcal{M}}=\{\mathbf{h}_{i}\}_{i\in\mathcal{M}}$, with $\mathbf{h}_{i}\in\mathbb{R}^{D}$ conditioning the prediction at position $i$. During training, the visible target tokens are taken from the clean latent sequence. During inference, the masked set at autoregressive round $r$ corresponds to the current active set $\mathcal{A}_{r}$, while the visible target tokens are the proposals committed in previous rounds. Each active position is therefore predicted from both the degraded observation and the progressively completed restoration context.

\paragraph{Spatially Aligned Degradation Conditioning.}
Flattening the latent grid into a sequence removes its explicit two-dimensional structure. DriftIR therefore applies rotary positional embeddings separately along the horizontal and vertical axes to preserve spatial relations in Transformer attention~\cite{su2024roformer}. To provide spatially aligned degradation conditioning, projected degraded-image features are injected into selected encoder and decoder blocks through cross-attention, where target-stream features serve as queries and degraded-image features serve as keys and values. Since both streams share the same two-dimensional coordinates, the cross-attention preserves direct spatial correspondence with the degraded observation. Its output is added through a learnable residual gate initialized to zero for stable feature integration. Detailed formulations are provided in Section~B of the supplementary material.

\paragraph{Conditional Diffusion Proposal Head.}
A lightweight conditional diffusion token head models the complete clean token at each masked position. During training, a clean target token is perturbed according to
\begin{equation}
\mathbf{z}_{t,i}
=
\sqrt{\bar{\alpha}_{t}}\,
\mathbf{z}_{x,i}
+
\sqrt{1-\bar{\alpha}_{t}}\,
\boldsymbol{\epsilon},
\qquad
\boldsymbol{\epsilon}
\sim
\mathcal{N}(\mathbf{0},\mathbf{I}),
\label{eq:token_forward_diffusion}
\end{equation}
where $t$ is the inner token-diffusion timestep and $\bar{\alpha}_{t}$ is determined by the diffusion noise schedule. Conditioned on $\mathbf{h}_{i}$ and position embedding $\mathbf{p}_{i}$, the token head predicts the injected noise and the learned variance used by the reverse process. The fixed embedding $\mathbf{p}_{i}$ conditions only the diffusion token head and is distinct from the two-dimensional rotary embeddings used in Transformer attention. At inference, the completed reverse process returns a continuous latent proposal
\begin{equation}
\mathbf{q}_{i}^{(r)}
\sim
p_{\phi}
\left(
\cdot
\mid
\mathbf{h}_{i}^{(r)}+\mathbf{p}_{i}
\right),
\qquad
i\in\mathcal{A}_{r}.
\label{eq:proposal_sampling}
\end{equation}
The diffusion head directly models the complete clean latent token rather than a residual relative to an auxiliary regression prediction. Its intermediate predicted-clean estimates form the trajectory used by the dynamic inference policy described below.

\paragraph{Training Objectives.}
The shared contextual representation is additionally supervised by a fidelity-oriented latent regression branch. Let
\begin{equation}
\hat{\mathbf{z}}_{i}^{\mathrm{reg}}
=
W_{\mathrm{reg}}\mathbf{h}_{i}
+
\mathbf{b}_{\mathrm{reg}}
\label{eq:regression_prediction}
\end{equation}
denote its prediction at position $i$. The regression loss is evaluated over the masked target positions:
\begin{equation}
\mathcal{L}_{\mathrm{reg}}
=
\mathbb{E}
\left[
\frac{1}{|\mathcal{M}|C}
\sum_{i\in\mathcal{M}}
\left\|
\hat{\mathbf{z}}_{i}^{\mathrm{reg}}
-
\mathbf{z}_{x,i}
\right\|_{2}^{2}
\right].
\label{eq:regression_loss}
\end{equation}
This objective provides fidelity-oriented supervision for the shared conditional representation. The regression prediction is not used as the final latent proposal during inference. The overall training objective is
\begin{equation}
\mathcal{L}
=
\mathcal{L}_{\mathrm{diff}}
+
\lambda_{\mathrm{reg}}
\mathcal{L}_{\mathrm{reg}},
\label{eq:training_objective}
\end{equation}
where $\mathcal{L}_{\mathrm{diff}}$ is the masked-token diffusion objective with epsilon-prediction and learned-variance supervision. Both objectives jointly optimize the shared Transformer representation. The trajectory-guided policy does not alter the training procedure: the model is trained with randomly sampled target masks, while the policy is applied only during inference and requires no policy-specific supervision.

\subsection{Predicted-Clean Trajectory Drift}
\label{sec:trajectory}

Consider an outer autoregressive round $r$, during which the diffusion token head generates a proposal $\mathbf{q}_{i}^{(r)}$ for each active position $i$. Let $\mathcal{W}=(t_{1},\ldots,t_{K})$ denote the selected inner diffusion timesteps ordered as they are visited during reverse sampling. At timestep $t$, let $\mathbf{z}_{t,i}^{(r)}$ denote the current noisy token state and $\hat{\boldsymbol{\epsilon}}_{\phi,i}^{(r,t)}$ the corresponding noise prediction. The predicted-clean estimate is
\begin{equation}
\hat{\mathbf{z}}_{0,i}^{(r,t)}
=
\frac{
\mathbf{z}_{t,i}^{(r)}
-
\sqrt{1-\bar{\alpha}_{t}}\,
\hat{\boldsymbol{\epsilon}}_{\phi,i}^{(r,t)}
}{
\sqrt{\bar{\alpha}_{t}}
}.
\label{eq:predicted_clean_estimate}
\end{equation}
The ordered sequence
$\big\{\hat{\mathbf{z}}_{0,i}^{(r,t_k)}\big\}_{k=1}^{K}$,
recorded during the reverse sampling pass that produces
$\mathbf{q}_{i}^{(r)}$, defines the predicted-clean trajectory of the proposal.

We compute the difference between consecutive predicted-clean estimates:
\begin{equation}
\Delta_{i}^{(r,k)}
=
\hat{\mathbf{z}}_{0,i}^{(r,t_{k})}
-
\hat{\mathbf{z}}_{0,i}^{(r,t_{k-1})},
\qquad
k=2,\ldots,K.
\label{eq:trajectory_difference}
\end{equation}
Because different latent channels may exhibit different variation scales, we normalize each channel using an offline calibration statistic:
\begin{equation}
d_{i}^{(r,k)}
=
\frac{1}{C}
\sum_{c=1}^{C}
\left(
\frac{
\Delta_{i,c}^{(r,k)}
}{
\sigma_{\Delta,c}+\epsilon
}
\right)^{2},
\label{eq:step_drift}
\end{equation}
where $\sigma_{\Delta,c}>0$ denotes the empirical variation scale of consecutive predicted-clean differences in channel $c$, and $\epsilon$ ensures numerical stability. The trajectory-drift score of the current proposal is then defined as
\begin{equation}
s_{i}^{(r)}
=
\frac{1}{K-1}
\sum_{k=2}^{K}
d_{i}^{(r,k)}.
\label{eq:trajectory_score}
\end{equation}
The channel scales are estimated from training-set trajectories and fixed during inference. A sensitivity analysis using test-set trajectories yields nearly identical results, indicating low sensitivity to the calibration split; further analyses are provided in Section~C of the supplementary material. A smaller $s_i^{(r)}$ means that the predicted-clean estimates of the current proposal exhibit lower variation across the selected reverse-sampling steps. DriftIR uses this position-wise trajectory-drift score as an inference-time commitment signal by comparing it with the round-dependent threshold. Because all required predicted-clean estimates are already produced during proposal sampling, computing the score requires no additional diffusion-head evaluations.

\subsection{Trajectory-Guided Dynamic Inference}
\label{sec:dynamic}

Let $\mathcal{A}_{r}$ denote the set of active positions at outer autoregressive round $r$. Active positions remain masked and are eligible to receive proposals, whereas positions outside $\mathcal{A}_{r}$ have already been committed and serve as visible restoration context. Inference starts with all target positions active, $\mathcal{A}_{0}=\{1,\ldots,N\}$. At each round, the Transformer recomputes conditional representations over the complete target grid using the degraded observation and the current committed context. The diffusion token head then generates a new proposal and predicted-clean trajectory for each position in $\mathcal{A}_{r}$, from which its trajectory-drift score is computed. DriftIR therefore adapts which masked positions receive new proposals across autoregressive rounds rather than introducing sparse Transformer execution.

\paragraph{Trajectory-Guided Commitment.}
DriftIR progressively relaxes the commitment threshold across autoregressive rounds:
\begin{equation}
\tau_{r}
=
\tau_{\mathrm{start}}
+
\left(
\tau_{\mathrm{end}}
-
\tau_{\mathrm{start}}
\right)
\min
\left(
\frac{r}{R_{\mathrm{ramp}}},
1
\right),
\label{eq:threshold_schedule}
\end{equation}
where $\tau_{\mathrm{end}}\geq\tau_{\mathrm{start}}$ and $R_{\mathrm{ramp}}$ controls the relaxation duration. Threshold-based commitment initially selects
\begin{equation}
\mathcal{C}_{r}^{\mathrm{th}}
=
\left\{
i\in\mathcal{A}_{r}
\;\middle|\;
s_{i}^{(r)}<\tau_{r}
\right\}.
\label{eq:threshold_commitment}
\end{equation}

To guarantee progress, the number of committed positions at round $r$ is lower-bounded by
\begin{equation}
m_{r}
=
\min
\left(
|\mathcal{A}_{r}|,
\max
\left(
1,
\left\lceil
\rho_{\min}N
\right\rceil
\right)
\right).
\label{eq:minimum_commitment}
\end{equation}
If $|\mathcal{C}_{r}^{\mathrm{th}}|<m_{r}$, the set is augmented with active positions having the lowest trajectory-drift scores until $m_{r}$ positions are selected. We denote the resulting commitment set by $\mathcal{C}_{r}$. This minimum-commitment constraint prevents excessively slow progress when few active positions satisfy the threshold. Empirically, sparse trajectory sampling is sufficient, the threshold schedule controls the quality--efficiency trade-off, and performance remains stable across moderate values of $\rho_{\min}$. Detailed sensitivity analyses are provided in Section~C of the supplementary material.

\paragraph{Commit, Remask, and Receive New Proposals.}
For every $i\in\mathcal{C}_{r}$, the proposal $\mathbf{q}_{i}^{(r)}$ is written into the restoration-token grid and becomes visible context in subsequent rounds. The active set is updated as
\begin{equation}
\mathcal{A}_{r+1}
=
\mathcal{A}_{r}
\setminus
\mathcal{C}_{r}.
\label{eq:active_set_update}
\end{equation}
Proposals at positions remaining in $\mathcal{A}_{r+1}$ are discarded, and these positions stay masked. In the next outer round, each position receives a newly sampled proposal conditioned on the updated committed context, rather than continuing the denoising trajectory of the rejected proposal. Consequently, different positions may undergo different numbers of proposal-generation rounds. Inference terminates independently for each image when no active positions remain, after which the completed latent grid is decoded using the frozen VAE decoder.

\section{Experiments}
\label{sec:experiments}

\subsection{Experimental Setup}
\label{sec:exp_setup}

\paragraph{Datasets.}
For blind face restoration, we train DriftIR on FFHQ~\cite{karras2019FFHQ} using the CodeFormer degradation pipeline~\cite{zhou2022codeformer} with the parameter ranges adopted by DifFace~\cite{yue2024difface}. We evaluate on paired CelebA-Test~\cite{liu2015celeba} and two unpaired real-world benchmarks, LFW~\cite{huang2008lfw} and WIDER~\cite{zhou2022codeformer}. For natural-image restoration, we retrain the same DriftIR architecture on LSDIR~\cite{li2023lsdir} using milder DiffBIR-style degradations~\cite{lin2024diffbir} and evaluate on DIV2K-val~\cite{agustsson2017ntire}.

\paragraph{Implementation details.}
The face-restoration model is trained for 600K iterations using AdamW~\cite{loshchilov2019adamw}, cosine learning-rate decay, and a peak learning rate of $5\times10^{-4}$. We use 20-step respaced proposal sampling with temperature $0.95$ and fixed offline-calibrated trajectory scales. Additional training and evaluation settings are provided in Section~A of the supplementary material.

\begin{figure}[t]
    \centering
    \includegraphics[width=\columnwidth]{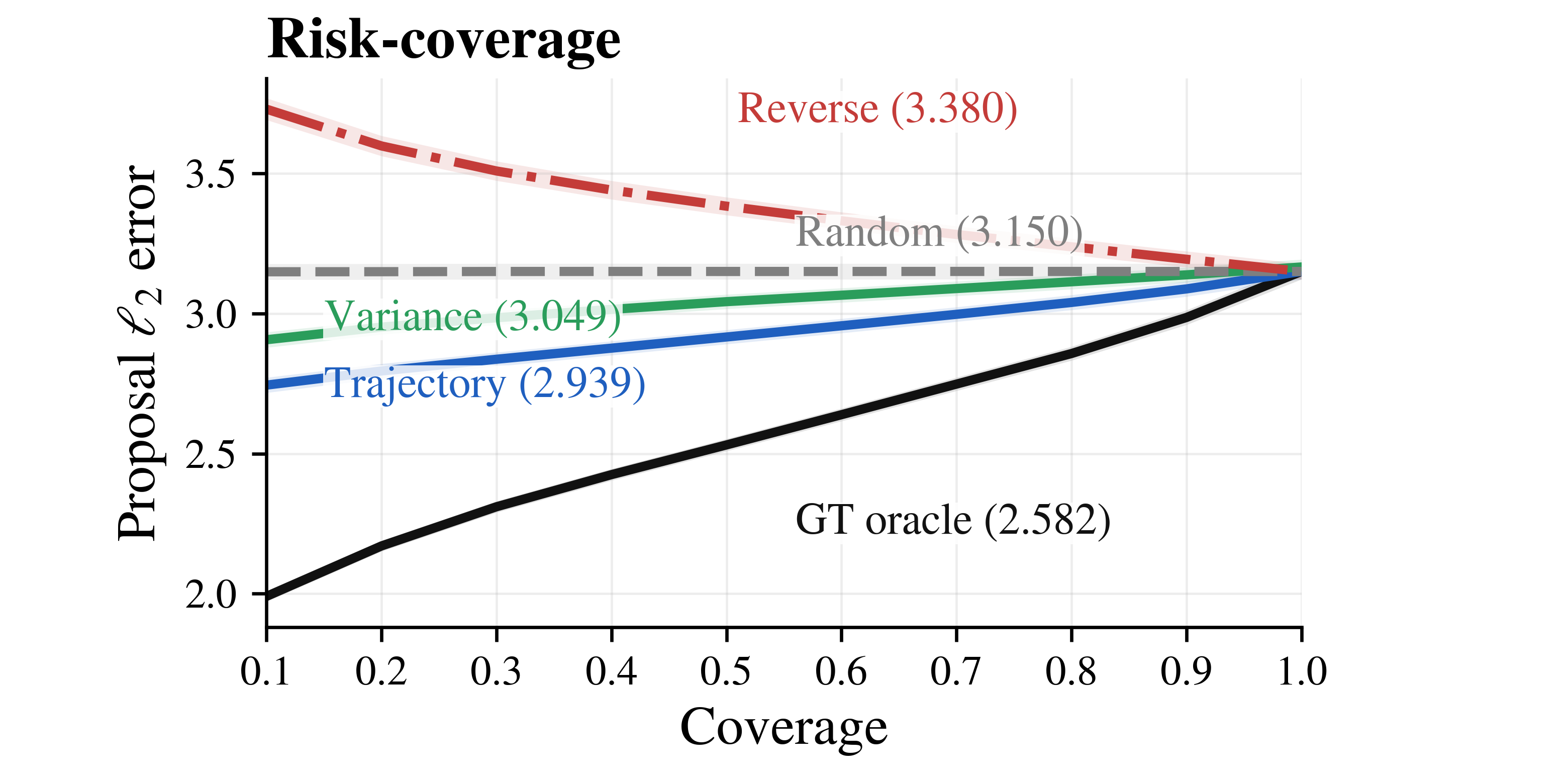}
    \caption{Trajectory-drift reliability on 500 CelebA-Test images. Risk--coverage curves compare GT-error oracle, trajectory-drift, variance-based, random, and reverse-drift rankings. Parentheses report AURC.}
    \label{fig:trajectory_reliability}
\end{figure}

\begin{figure*}[t]
    \centering
    \includegraphics[width=\textwidth]{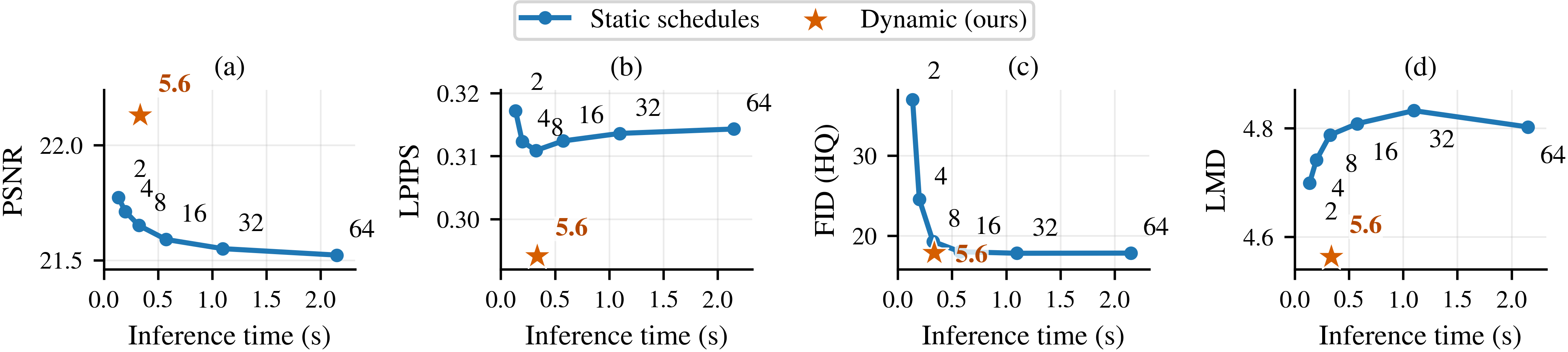}
    \caption{Comparison between static and trajectory-guided inference on CelebA-Test. Numeric labels denote autoregressive-round counts.}
    \label{fig:dynamic_inference}
\end{figure*}

\begin{table*}[t]
\centering
{\small
\setlength{\tabcolsep}{2.2pt}
\renewcommand{\arraystretch}{1.05}
\begin{tabular}{@{}lcccccc ccc ccc@{}}
\toprule
\multirow{2}{*}{Method}
&
\multicolumn{6}{c}{CelebA-Test}
&
\multicolumn{3}{c}{WIDER-Test}
&
\multicolumn{3}{c}{LFW-Test}
\\
\cmidrule(lr){2-7}
\cmidrule(lr){8-10}
\cmidrule(lr){11-13}
&
PSNR$\uparrow$
&
SSIM$\uparrow$
&
Deg.(HQ)$\downarrow$
&
LMD(HQ)$\downarrow$
&
LPIPS$\downarrow$
&
FID$_{\mathrm{HQ}}\downarrow$
&
NIQE$\downarrow$
&
FID$_{\mathrm{FFHQ}}\downarrow$
&
LMD$\downarrow$
&
NIQE$\downarrow$
&
FID$_{\mathrm{FFHQ}}\downarrow$
&
LMD$\downarrow$
\\
\midrule

CodeFormer
& 21.57
& 0.5872
& 72.80
& 5.6150
& 0.3529
& 23.18
& 4.118
& 39.22
& \underline{4.272}
& 4.376
& 52.84
& 2.761
\\

RestoreFormer++
& 20.86
& 0.5390
& 72.59
& 6.2801
& 0.4063
& 58.94
& \textbf{3.719}
& 45.45
& 4.297
& \underline{3.843}
& 50.71
& 2.489
\\

VQFR
& 20.26
& 0.5173
& 75.54
& 6.7967
& 0.4404
& 68.39
& 4.037
& 39.12
& 4.403
& \textbf{3.841}
& 51.28
& 2.759
\\
\midrule

DifFace
& \textbf{22.39}
& \textbf{0.6431}
& 75.06
& 5.1087
& 0.3463
& 22.30
& 4.236
& 37.86
& 4.438
& 3.896
& 46.54
& 3.377
\\

DiffBIR
& 22.22
& 0.5939
& \underline{70.18}
& \underline{4.7862}
& 0.3742
& 28.41
& 5.912
& \underline{35.81}
& 4.290
& 5.137
& \textbf{38.70}
& 2.475
\\

PMRF
& \underline{22.25}
& 0.6302
& 70.57
& 5.3443
& \underline{0.3321}
& \underline{18.42}
& 4.032
& 40.36
& \textbf{4.036}
& 3.846
& 48.96
& \textbf{2.196}
\\
\midrule

VARSR
& 19.31
& 0.5281
& 75.43
& 7.8581
& 0.4773
& 83.64
& 6.235
& 53.98
& 5.390
& 6.533
& 46.93
& 2.592
\\

\textbf{DriftIR}
& 22.13
& \underline{0.6321}
& \textbf{69.20}
& \textbf{4.5632}
& \textbf{0.2941}
& \textbf{17.86}
& \underline{4.010}
& \textbf{35.67}
& 4.344
& 3.993
& \underline{46.02}
& \underline{2.438}
\\
\bottomrule
\end{tabular}
}
\caption{Face restoration on paired CelebA-Test and unpaired real-world benchmarks. For the real-world benchmarks, FID is computed against FFHQ, while LMD is computed against the degraded input (LQ).}
\label{tab:face_restoration}
\end{table*}

\begin{table}[t]
\centering
\small
{\setlength{\tabcolsep}{0.6mm}
\begin{tabular}{lccccc}
\toprule
Ranking &
PSNR $\uparrow$ &
SSIM $\uparrow$ &
LPIPS $\downarrow$ &
DISTS $\downarrow$ &
FID$_{\mathrm{HQ}}$ $\downarrow$ \\
\midrule
GT oracle
& 22.696
& 0.6531
& 0.2556
& 0.1593
& 20.232 \\
\midrule
Trajectory (Ours)
& \textbf{22.145}
& \textbf{0.6340}
& \textbf{0.2939}
& \textbf{0.1765}
& \textbf{18.127} \\
Variance
& \underline{21.789}
& \underline{0.6159}
& 0.3148
& 0.1823
& 29.082 \\
Random
& 21.734
& 0.6130
& \underline{0.3128}
& \underline{0.1783}
& \underline{26.867} \\
Reverse
& 21.040
& 0.5705
& 0.3658
& 0.2113
& 57.435 \\
\bottomrule
\end{tabular}
}
\caption{Matched-count ranking comparison on CelebA-Test.}
\label{tab:matched_coverage}
\end{table}

\paragraph{Evaluation protocol.}
On CelebA-Test, we report PSNR, SSIM~\cite{wang2004ssim}, LPIPS~\cite{zhang2018lpips}, FID~\cite{heusel2017fid} against the paired HQ set, ArcFace embedding angle (Deg.)~\cite{deng2019arcface}, and landmark distance (LMD)~\cite{gu2022vqfr}. Deg. and LMD(HQ) measure identity-feature and facial-landmark discrepancies, respectively, against the paired HQ target. On the unpaired real-world benchmarks, we report NIQE~\cite{mittal2013niqe} and FID against FFHQ. LMD(LQ) on WIDER and LFW measures facial-landmark consistency with the degraded input. On DIV2K, we report PSNR, SSIM, LPIPS, MUSIQ~\cite{ke2021musiq}, MANIQA~\cite{yang2022maniqa}, and CLIPIQA~\cite{wang2023clipiqa}.

\begin{figure*}[t]
  \centering
  \includegraphics[width=\linewidth]{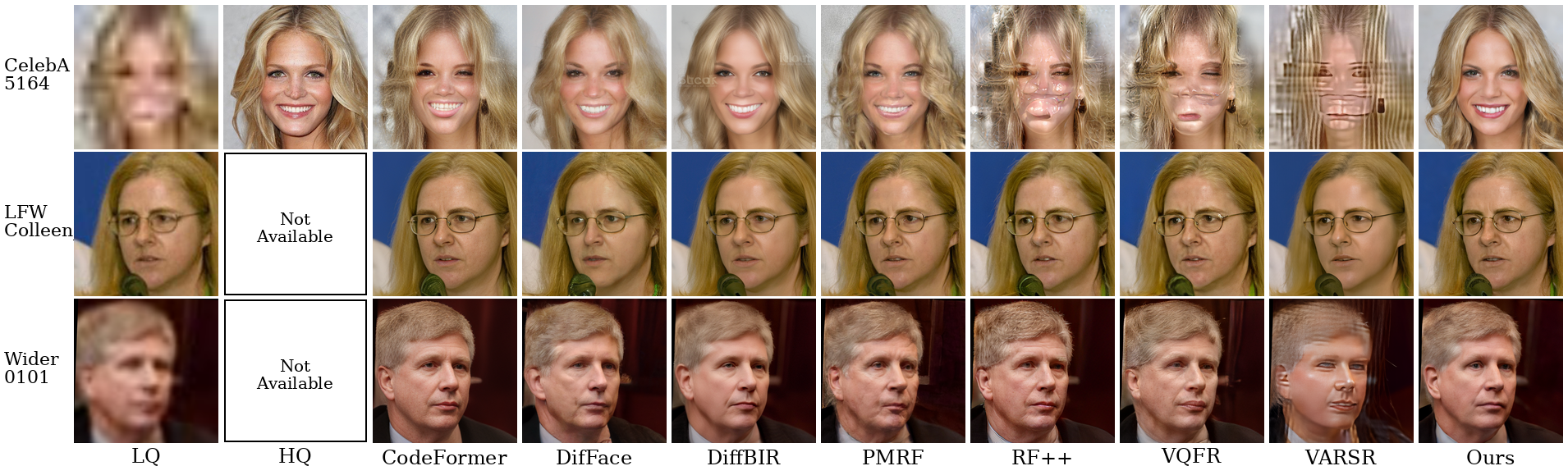}
  \caption{
  Visual comparison on synthetic and real-world face restoration benchmarks.
  }
  \label{fig:visual_comp_face}
\end{figure*}

\begin{table}[t]
\centering
\footnotesize
\setlength{\tabcolsep}{8pt}
\begin{tabular}{lcccc}
\toprule
\multirow{2}{*}{Metric}
& \multicolumn{2}{c}{DiffBIR}
& \multicolumn{2}{c}{PGDiff} \\
\cmidrule(lr){2-3}
\cmidrule(lr){4-5}
& $s=.10$ & Traj. & Original & Traj. \\
\midrule
PSNR $\uparrow$
& 22.588 & \textbf{22.617}
& 19.575 & \textbf{19.728} \\

SSIM $\uparrow$
& 0.6151 & \textbf{0.6232}
& 0.5979 & \textbf{0.5998} \\

LPIPS $\downarrow$
& 0.3661 & \textbf{0.3618}
& 0.4022 & \textbf{0.4000} \\

DISTS $\downarrow$
& \textbf{0.2259} & 0.2265
& 0.2019 & \textbf{0.2017} \\

FID$_{\rm HQ}$ $\downarrow$
& \textbf{30.049} & 30.220
& 23.633 & \textbf{23.452} \\
\midrule

Time (s) $\downarrow$
& 13.102 & \textbf{5.684}
& 6.117 & \textbf{6.034} \\

Mem. (GiB) $\downarrow$
& 13.88 & \textbf{7.35}
& 4.243 & \textbf{1.025} \\
\bottomrule
\end{tabular}
\caption{Transfer of trajectory guidance under 100 UNet NFE. PGDiff results use $s=0.025$.}
\label{tab:trajectory_transfer}
\end{table}

\begin{table}[t]
\centering
{\small
\setlength{\tabcolsep}{0.8mm}
\begin{tabular}{@{}lcccccc@{}}
\toprule
Method
&
\shortstack{PSNR$\uparrow$}
&
\shortstack{SSIM$\uparrow$}
&
\shortstack{LPIPS$\downarrow$}
&
\shortstack{MUSIQ$\uparrow$}
&
\shortstack{M-IQA$\uparrow$}
&
\shortstack{C-IQA$\uparrow$}
\\
\midrule
OSEDiff
& \textbf{19.95}
& \textbf{0.476}
& 0.448
& 61.75
& 0.382
& 0.614
\\

StableSR
& \underline{19.65}
& 0.445
& 0.547
& 46.85
& 0.316
& 0.543
\\

DiffBIR
& 19.46
& 0.403
& 0.530
& 60.32
& 0.489
& 0.646
\\

VARSR
& 19.32
& 0.461
& 0.461
& 70.43
& 0.501
& \underline{0.732}
\\

SeeSR
& 19.19
& 0.448
& 0.445
& \underline{70.55}
& \textbf{0.536}
& 0.731
\\
\midrule
Static
& 18.63
& 0.419
& \underline{0.426}
& 70.10
& 0.465
& 0.699
\\

\textbf{DriftIR}
& 19.38
& \underline{0.464}
& \textbf{0.425}
& \textbf{70.79}
& \underline{0.518}
& \textbf{0.738}
\\
\bottomrule
\end{tabular}
}
\caption{DIV2K-val results on representative full-reference and no-reference metrics. M-IQA and C-IQA denote MANIQA and CLIPIQA, respectively. Static denotes DriftIR with static inference. Best and second-best results are highlighted in bold and underlined.}
\label{tab:div2k}
\end{table}

\begin{figure}[t]
  \centering
  \includegraphics[width=\linewidth]{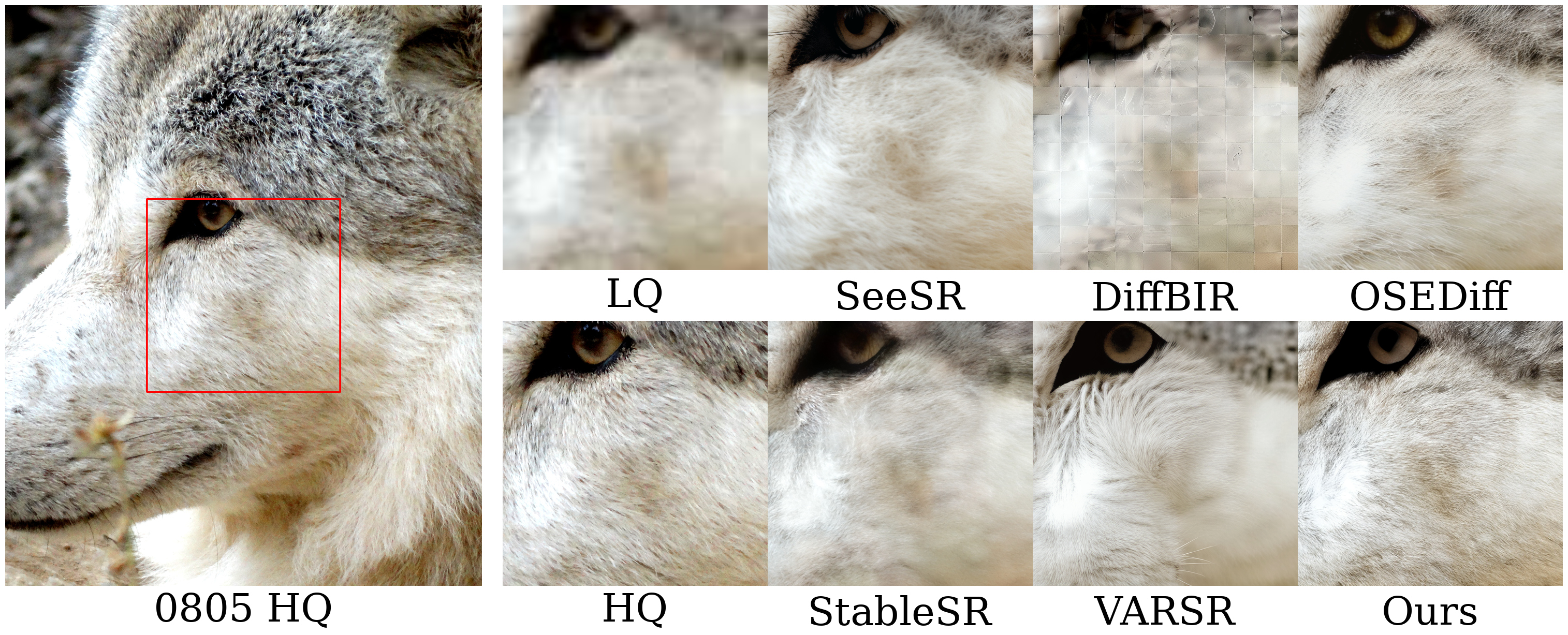}
  \caption{Visual comparison on the DIV2K validation dataset.}
  \label{fig:div2k}
\end{figure}

\subsection{Analysis of Trajectory-Guided Inference}
\label{sec:trajectory_analysis}

\paragraph{Trajectory reliability.}
We record the trajectory-drift score $s_i^{(r)}$ and current proposal error $e_i^{(r)}=\|\mathbf{q}_i^{(r)}-\mathbf{z}_{x,i}\|_2^2/C$ for active positions on CelebA-Test. As shown in Figure~\ref{fig:trajectory_reliability}, ascending drift ranking yields lower mean proposal error than variance-based and random rankings across coverage levels, whereas reverse-drift ranking performs substantially worse. These results show that trajectory drift provides a useful, though imperfect, signal for prioritizing current proposals for commitment.

\paragraph{Matched-count proposal ranking.}
To isolate proposal ranking from the commitment schedule, all policies use the same checkpoint, sampling settings, and per-image, per-round commitment counts. We compare ascending trajectory drift against a privileged GT-error oracle, learned-variance ranking, random ranking, and descending trajectory drift. As shown in Table~\ref{tab:matched_coverage}, trajectory drift outperforms all practical alternatives across all reported metrics, while reverse ranking performs worst. Additional ranking policies, together with their definitions and implementation details, are provided in Section~D of the supplementary material.

\paragraph{Quality--compute trade-off.}
We compare trajectory-guided inference with static masked-autoregressive schedules using the same checkpoint and proposal sampler. Static inference fixes a random token order for each image and reveals tokens according to a cosine mask schedule, whereas DriftIR recomputes trajectory scores and commitment decisions at every round. Figure~\ref{fig:dynamic_inference} reports restoration quality against inference time measured on $512\times512$ images with a batch size of 16, with labels indicating autoregressive-round counts.

\paragraph{Transfer to existing diffusion restorers.} 
To examine whether trajectory drift remains useful outside DriftIR, we adapt it to DiffBIR~\cite{lin2024diffbir} and PGDiff~\cite{yang2023pgdiff} through model-specific inference-time integrations, without retraining or additional UNet evaluations. In DiffBIR, trajectory drift spatially reweights the correction toward the restoration estimate produced by its first stage; in PGDiff, it reweights the existing correction toward the timestep-dependent restoration target predicted by its RRDB. Runtime and peak memory are measured with a batch size of one. As shown in Table~\ref{tab:trajectory_transfer}, the DiffBIR variant improves PSNR, SSIM, and LPIPS while slightly worsening DISTS and FID, and avoids the decoder-backward guidance used by the original method, substantially reducing runtime and peak memory. For PGDiff, the quality changes are modest, while an autograd-free evaluation of the correction substantially reduces peak memory with comparable runtime. These results show that trajectory drift can serve as a reusable inference-time spatial signal in different diffusion restoration pipelines. More details are provided in Section~E of the supplementary material.

\subsection{Comparisons with State-of-the-Art Methods}
\label{sec:restoration_results}

\paragraph{Face restoration.}
Table~\ref{tab:face_restoration} compares DriftIR with representative face restoration methods. On CelebA-Test, DriftIR achieves competitive PSNR and SSIM and the best LPIPS, FID(HQ), Deg.(HQ), and LMD(HQ). On the real-world benchmarks, it obtains the best WIDER FID and the second-best LFW FID.

\paragraph{Natural-image restoration.}
On DIV2K-val (Table~\ref{tab:div2k}), DriftIR achieves the best LPIPS, MUSIQ, and CLIPIQA, together with the second-best SSIM and MANIQA among the compared methods.

Additional ablation studies are provided in Section~B of the supplementary material.

\section{Conclusion}
\label{sec:conclusion}

We presented DriftIR, which couples continuous masked autoregression with diffusion-based latent proposal generation and introduces trajectory-guided dynamic commit--remask inference within this framework. DriftIR derives a position-wise trajectory-drift signal from intermediate predicted-clean estimates already produced during proposal sampling and uses it to guide commitment decisions without policy-specific supervision, a separate confidence model, or additional denoiser evaluations. Experiments on face and natural-image restoration show that trajectory guidance improves the quality--efficiency trade-off over static inference, while transfer studies on DiffBIR and PGDiff further demonstrate that trajectory drift can serve as a reusable inference-time spatial signal across different diffusion restoration pipelines.

\section{Acknowledgments}
This work was supported by the National Natural Science Foundation of China under Grant 62401064 and by the Fundamental Research Funds for the Central Universities under Grants 2026YB042 and 2026JX045.

\bibliography{main}

\end{document}